\RequirePackage[T1]{fontenc}
\documentclass[letterpaper, 10pt, conference]{ieeeconf} 

\IEEEoverridecommandlockouts                              
\usepackage{graphicx}
\usepackage{amsmath,amssymb}
\usepackage{booktabs}     
\usepackage{xcolor}
\usepackage{cite}
\usepackage{caption}
\usepackage{algorithm}
\usepackage{algpseudocode}
\let\labelindent\undefined
\usepackage{enumitem}     
\usepackage{pifont}       
\usepackage{xspace}

\usepackage{placeins}     
\usepackage{cuted}        
\usepackage{capt-of}      
\definecolor{linkblue}{RGB}{0,51,153}
\usepackage[colorlinks=true,linkcolor=linkblue,citecolor=black,urlcolor=linkblue]{hyperref} 
\hypersetup{pdfauthor={}}

\newcommand{\systemname}{ORCAs}
\newcommand{\sysname}{\textsc{\systemname}\xspace}

\newcommand{\ie}{i.e.,\xspace}

\title{
  \LARGE \bf \systemname: Orchestrated Coding Agents for Scalable Demonstration Generation via Planning Program Synthesis
}

\author{
Makoto Sato$^{1,2}$,
Nobuaki Fukuchi$^{2}$,
and Kei Kase$^{2}$%
\thanks{$^{1}$The University of Tokyo, Tokyo, Japan.}%
\thanks{$^{2}$NVIDIA Japan, Tokyo, Japan.}%
\thanks{Email: \texttt{makoto.sato@weblab.t.u-tokyo.ac.jp}}%
}

\begin{document}

\bstctlcite{IEEEtranBSTCTL:agentictamp}
\maketitle

\begin{strip}
  \vspace{-6.0em}
  \begin{center}
    \begin{minipage}{\textwidth}
      \includegraphics[width=\textwidth]{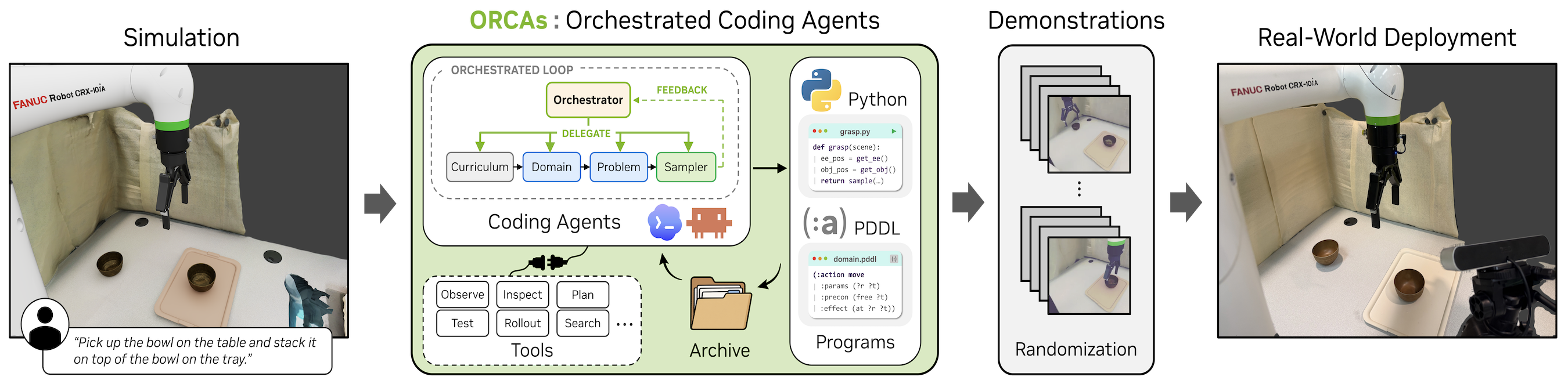}
      \captionof{figure}{\textbf{Overview of \sysname{}.}
        \sysname{} takes a simulation environment and a task instruction. An Orchestrator Agent coordinates coding agents that author a TAMP program consisting of a PDDL task model and Python predicate tests, motion samplers, and trajectory checker. The agents inspect scene geometry, plan symbolically, roll out motions in the simulator, and reuse code verified on prior tasks. Rolling out the program under randomized object placements generates demonstrations, and repeating authoring and rollout across tasks yields training data for real-world imitation-learning policies.
      }
      \label{fig:overview}
      \vspace{-1.0em}
    \end{minipage}
  \end{center}
\end{strip}

\thispagestyle{empty}
\pagestyle{empty}

\begin{abstract}
Generalist robot policies require large, diverse datasets, but collecting real-world demonstrations that cover many tasks and environments is costly. Simulation complements real-world collection through parallel execution and automatic resets. Producing successful demonstrations in simulation still requires task experts, which existing pipelines obtain from source demonstrations or manually written task programs. We present \sysname{} (Orchestrated Coding Agents), a framework that constructs reusable task and motion planning (TAMP) experts from language instructions and privileged simulator state without source demonstrations. Coding agents inspect scene geometry, consult documentation, and use planning and execution tools to develop and repair each expert's task model, predicate tests, motion samplers, and trajectory checker. Archived code supports program authoring for new tasks, while validated programs generate demonstrations without further coding-model calls. \sysname{} achieves 92.7\% mean program success on LIBERO-PRO and higher success than CaP-Agent0 and RATs on four deformable manipulation and assembly tasks. Archive reuse improves final task coverage under both position and task perturbations with a fixed token budget. In a simulation reconstructed from a real-world workspace, \sysname{} generates 1{,}000 demonstrations per task end to end in 110\,min on average. Policies trained on the generated demonstrations achieve a mean success rate of 85\% across two real-world manipulation tasks.
\end{abstract}

\section{Introduction}
\label{sec:intro}

Generalist robot policies require large datasets spanning diverse tasks, objects, and environments~\cite{openx2024embodiment,lin2024datascaling}. Collecting such data through teleoperation is labor-intensive and requires robot hardware~\cite{khazatsky2024droid}. Handheld manipulation interfaces~\cite{chi2024universal,zhaxizhuoma2025fastumi} and egocentric videos~\cite{kareer2025egomimic,zheng2026egoscale} record human manipulation data without a robot, but people still perform each task in the real world and may need to set up and reset scenes manually.

Simulation offers a complementary route because GPU-accelerated simulators run many environments in parallel, reset automatically, and randomize scene configurations~\cite{mittal2025isaaclab}. Demonstration collection therefore needs no additional robot hardware or manual resets, and its capacity can expand with available computational resources. Recent studies train vision-language-action models on demonstrations generated in simulation~\cite{zhou2026sim1,tian2025interndataa1}.

Turning this capacity into training data requires an expert that completes the intended task across scene configurations. Existing pipelines obtain this expert from human demonstrations~\cite{mandlekar2023mimicgen} or manually written task programs~\cite{dalal2023optimus}. Recent approaches generate task programs but still ground them in manually annotated keypoints or poses and predefined skill libraries~\cite{hua2024gensim2,chen2025robotwin2}. The expert for each new task thus remains a manual input. We study how to construct and validate such experts automatically from a language instruction and privileged simulator state, and how to reuse them across tasks. Demonstration collection in simulation then extends to new tasks without source demonstrations or manual annotations.

Agentic frameworks can develop these experts by interacting with the simulator. They place a large language model (LLM) in a persistent loop where it selects tools, writes code, observes results, and chooses next actions, while the framework supplies execution, feedback, and retained context. Robot coding agents already combine code generation with execution feedback and retained skills~\cite{fu2026capx,zhang2026playful}, but reliable execution across varied task configurations remains difficult for these agents.

We propose \textbf{\sysname{}} (\textbf{OR}chestrated \textbf{C}oding \textbf{A}gent\textbf{s}), which constructs reusable task and motion planning (TAMP) experts~\cite{garrett2021integrated,dalal2023optimus} from a language instruction and privileged simulator state. In \sysname{}, an expert is a TAMP program with two parts. A task model written in the Planning Domain Definition Language (PDDL) declares the objects, predicates, actions with their preconditions and effects, and the goal. Python code connects this model to the simulator. Predicate tests evaluate whether each predicate holds in the simulator state, motion samplers propose end-effector targets and gripper commands for each action, and a trajectory checker judges task completion from recorded states.

\sysname{} operates in two stages, program authoring and demonstration generation (Fig.~\ref{fig:overview}). In authoring, an Orchestrator Agent coordinates specialized coding agents that write each part of the program, test it through symbolic planning and simulator rollouts, and repair it from the observed failures. Authoring needs no source demonstrations or human intervention, and the program is frozen once it succeeds from the development state and additional validation states. \sysname{} archives verified code and reuses it when authoring programs for new tasks. In generation, the frozen program runs in parallel simulation environments, computes motions for new object placements, and records the rollouts accepted by its trajectory checker, without further coding-model calls.

In simulation, \sysname{} achieves 92.7\% mean program success on LIBERO-PRO~\cite{zhou2025liberopro} and exceeds CaP-Agent0~\cite{fu2026capx} and RATs~\cite{zhang2026playful} on four deformable manipulation and assembly tasks. Archive reuse increases the number of tasks solved under both position and task perturbations with a fixed token budget for program authoring. After authoring, a frozen program running in 64 parallel environments collects 1{,}000 demonstrations per task in 62\,min on average, and policies trained on these demonstrations achieve 75\% and 95\% success on two real-world manipulation tasks.

\noindent\textbf{Contributions.}
\begin{enumerate}[leftmargin=1.4em,itemsep=1pt,topsep=1pt]
  \item We introduce an agentic framework with an Orchestrator Agent that coordinates coding agents to construct, validate, and repair reusable TAMP experts from language instructions and privileged simulator state, without source demonstrations.
  \item We demonstrate that the framework develops programs that solve diverse manipulation tasks, including deformable object manipulation and contact-rich assembly, with higher overall success than the evaluated coding-agent baselines. Archive reuse also improves task coverage under a fixed token budget.
  \item We show that validated experts generate training demonstrations in parallel and that policies trained on these demonstrations succeed on two real-world manipulation tasks.
\end{enumerate}

\begin{figure*}[!t]
  \centering
  \includegraphics[width=0.95\textwidth]{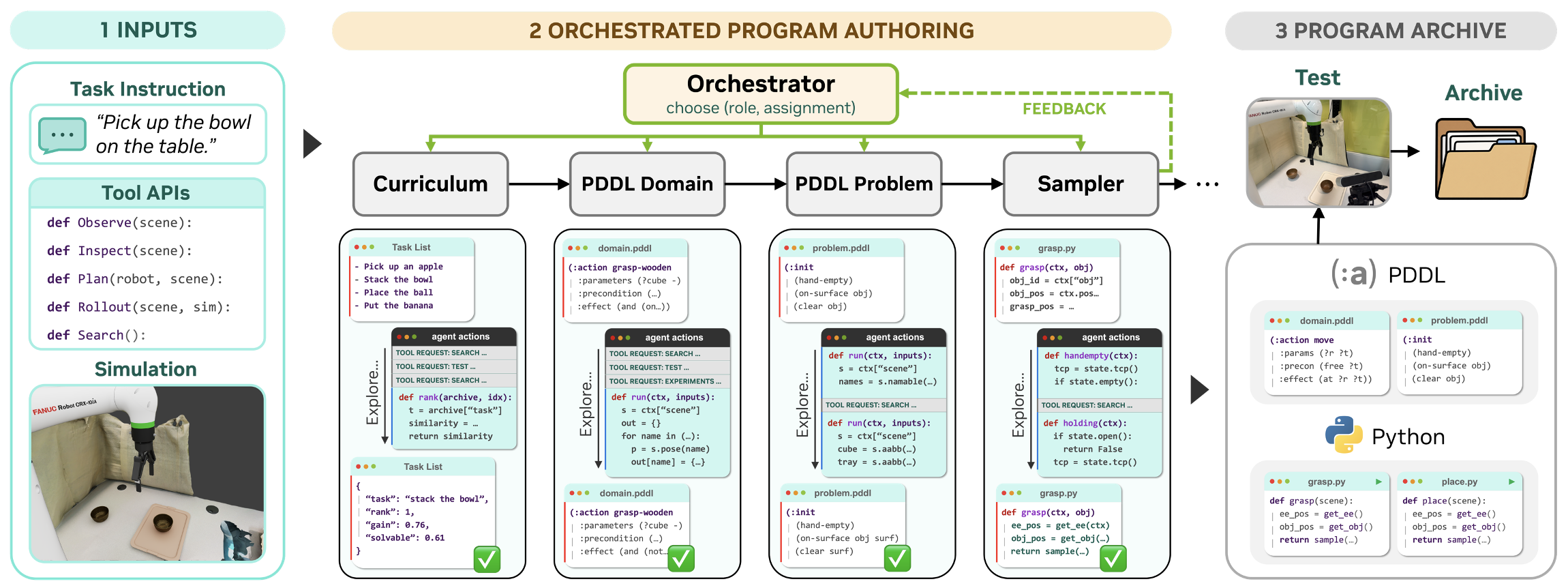}
  \caption{\textbf{Program authoring in \sysname{}.}
  Given a task instruction, tool APIs, and a simulator, the Orchestrator Agent coordinates specialized agents that iteratively construct and verify the task curriculum, the PDDL domain and problem that form the task model, and the Python predicate tests, motion samplers, and trajectory checker. The agents improve their outputs through archive search, planning, testing, and rollout, after which verified PDDL and Python code is stored in the program archive for reuse on later tasks.}
  \label{fig:method}
\end{figure*}
\section{Related Work}
\label{sec:related}

\subsection{Demonstration Synthesis for Policy Learning}
\label{sec:rw_data}
Generating demonstrations in simulation requires an expert that supplies the task behavior. OPTIMUS trains visuomotor policies on demonstrations from a hand-built TAMP supervisor with privileged state access~\cite{dalal2023optimus}. GenSim2 and RoboTwin~2.0 let an LLM write expert programs that call predefined skills on annotated keypoints or poses~\cite{hua2024gensim2,chen2025robotwin2}. ExpertGen improves imperfect human-provided or LLM-scripted demonstrations by training a steering policy for a frozen diffusion prior with reinforcement learning~\cite{xu2026expertgen}. Each route still starts from a hand-built domain, manual annotations, or seed trajectories with a task reward.

Real2Sim pipelines reconstruct the deployment scene to collect data in simulation. RialTo scans the scene into an articulated digital twin, where reinforcement learning robustifies a policy learned from teleoperated demonstrations~\cite{torne2024rialto}. ACDC assembles digital cousin scenes from one image and collects demonstrations with scripted skills~\cite{dai2024acdc}. Real2Render2Real renders demonstrations from object scans and one human video without dynamics simulation~\cite{yu2025real2render2real}. DREAM reconstructs the workspace from handheld video and pairs LLM-selected goals with a predefined TAMP supervisor~\cite{sato2026dream}. Task behavior still comes from human demonstrations, scripted skills, or a fixed planning domain.

Real2Sim pipelines supply the environment, and \sysname{} supplies the TAMP expert. It authors the TAMP program, namely the task model, predicate tests, motion samplers, and trajectory checker, from privileged simulator state and execution feedback, without source demonstrations, task-specific supervisors, or manual annotations. Sec.~\ref{sec:exp4} evaluates \sysname{} in a reconstructed workspace.

\subsection{Large Language Models for TAMP}
\label{sec:rw_models}
LLMs connect instructions to continuous robot motion through planning interfaces. LLM$^3$ proposes sequences of predefined primitive actions with continuous parameters and revises them from motion-planning feedback on collisions and reachability~\cite{wang2024llm3}. PRoC3S generates a skill-sequence program and a parameter-sampling domain from supplied skills and samplers, revises the program from simulated constraint violations, and keeps LLM calls out of parameter search~\cite{curtis2025proc3s}. AutoTAMP translates instructions into signal temporal logic for trajectory planning and repairs the translation with syntax checks and LLM assessment of planned states~\cite{chen2024autotamp}. All three guide planning through supplied skills or specification languages.

Other methods let LLMs acquire action models and predicate definitions themselves. CLIMB generates PDDL models and Python predicate-grounding functions over supplied executable actions, revising them when predicted and observed logical states disagree~\cite{byrnes2025climb}. PDDLLM derives physically constrained predicates from simulation and obtains actions from one demonstration, and its Logical Constraint Adapter converts action effects into motion-planning constraints~\cite{huang2026pddllm}. The actions still come from a supplied set or a demonstration.

\sysname{} likewise constructs the task model and predicate tests through simulator feedback. Unlike CLIMB, it also authors the motion samplers that connect the task model to robot motion. Unlike PDDLLM, it needs no source demonstration and authors samplers rather than deriving motion constraints from action effects.

\subsection{Coding Agents for Robot Manipulation}
\label{sec:rw_agents}
Robot coding agents extend Code as Policies, which expresses behavior as programs over provided APIs~\cite{liang2023codeaspolicies}, by revising programs from execution feedback and retaining code or repair knowledge for reuse. CaP-Agent0 iteratively generates code over low-level primitives from textual feedback on visual changes and combines candidates proposed in parallel~\cite{fu2026capx}. Its helper library, synthesized from successful executions, persists across trials. RATs acquires reusable code skills by proposing and practicing exploratory tasks before downstream tasks are specified, then retrieves these skills from the resulting frozen library to guide code generation and repair for new tasks~\cite{zhang2026playful}. ASPIRE also accumulates experience across tasks, diagnosing failures from multimodal execution traces and exploring alternative programs by evolutionary search~\cite{lu2026aspire}. Validated repairs become reusable guidance for subsequent tasks. Reliable execution under position and task perturbations remains difficult.

\sysname{} uses such agents to develop reusable experts. They inspect privileged simulator state and geometry, consult documentation, and combine planning with code execution to investigate and validate solutions. The resulting TAMP programs generate demonstrations in parallel across varied object placements without further coding-model calls, linking autonomous expert development to scalable data generation.
\section{Method}
\label{sec:method}

\sysname{} authors a TAMP program with coding agents and then executes the frozen program in parallel to generate demonstrations. Fig.~\ref{fig:method} illustrates the authoring stage, in which agents alternate between writing code and testing it in the simulator. Sec.~\ref{sec:problem_setup} defines the task and the TAMP program. Sec.~\ref{sec:m_agents} describes how coding agents author and repair the program, and Sec.~\ref{sec:m_grounding} explains how execution and validation test it and return feedback for repair. Sec.~\ref{sec:m_archive} describes the archive that supports authoring for new tasks, and Sec.~\ref{sec:m_collection} describes demonstration generation with the frozen program.

\subsection{Problem Formulation and Program Representation}
\label{sec:problem_setup}

The input is a language instruction $\ell$ and a simulator $\mathcal X$ with robot controllers. Agents can query privileged simulator state, namely object geometry, poses, articulation states, robot properties, and images, through read-only interfaces. No source demonstrations, task-specific supervisors, or manual annotations are provided. We denote a simulator state by $x$. The output program $\mathcal C=(\mathcal D,\mathcal Q,\Phi,\Sigma,c)$ comprises a task model, namely a symbolic domain $\mathcal D$ and problem $\mathcal Q$ expressed in PDDL, together with predicate tests $\Phi$, motion samplers $\Sigma$, and a trajectory checker $c$ implemented in Python.

The domain $\mathcal D=\langle\mathcal P,\mathcal A\rangle$ defines the predicates $\mathcal P$, namely named relations over objects, and the action operators $\mathcal A$, \ie action templates whose preconditions and effects are stated over $\mathcal P$. The problem $\mathcal Q=\langle\mathcal O,\mathcal I,\mathcal G\rangle$ specifies the typed objects $\mathcal O$, the initial facts $\mathcal I$, and the goal conditions $\mathcal G$ that formalize the instruction $\ell$. A symbolic planner uses A$^\star$ search to obtain a plan skeleton $\hat\pi=(a_1,\ldots,a_L)$ that reaches $\mathcal G$ from $\mathcal I$ under this model. Each action $a_i=\alpha_i(\mathbf o_i;\theta_i)$ has a symbolic part and a continuous part. The symbolic part $\bar a_i=\alpha_i(\mathbf o_i)$ applies an operator $\alpha_i\in\mathcal A$ to objects $\mathbf o_i$ in $\mathcal O$ and is fixed by the skeleton. The continuous part $\theta_i$ collects the robot parameters that realize the action, here end-effector targets and gripper commands, and remains a free variable in $\hat\pi$~\cite{garrett2021integrated,silver2023predicate}.

Motion samplers bind the continuous parts at execution time. Each operator $\alpha$ has one sampler $\sigma_\alpha\in\Sigma$. For action $a_i$, $\sigma_{\alpha_i}$ proposes candidates $\theta_i\sim\sigma_{\alpha_i}(x_{i-1},\mathbf o_i)$ from the state $x_{i-1}$ reached after $a_{i-1}$, where $x_0$ is the initial state, and the robot controllers execute $a_i$ to reach $x_i$ or report an execution fault. Each predicate $p\in\mathcal P$ has a test $\varphi_p\in\Phi$ that maps a simulator state and object arguments to a truth value. The runtime uses these tests to check whether the preconditions of $a_i$ hold in $x_{i-1}$ and its effects hold in $x_i$. The trajectory checker $c$ maps the state sequence $(x_0,\ldots,x_L)$ to accept or reject, judging whether the task was completed. A binding $\theta_1,\ldots,\theta_L$ that executes without an execution fault and is accepted by $c$ turns $\hat\pi$ into an executable plan $\pi$. Finding such a binding is a constraint satisfaction problem over the unbound parameters, which Sec.~\ref{sec:m_grounding} solves by backtracking search over sampler outputs with the skeleton fixed.

\subsection{Program Authoring with Coding Agents}
\label{sec:m_agents}

Program authoring proceeds through assignments from the \textbf{Orchestrator Agent}, which selects what to develop or repair based on the current program and test results. Each assignment invokes a specialist's tool-use loop, and the resulting code and feedback inform the next assignment. The \textbf{Domain} and \textbf{Problem Agents} write the PDDL task model, while the \textbf{Grounding}, \textbf{Sampler}, and \textbf{Checker Agents} implement the predicate tests $\Phi$, motion samplers $\Sigma$, and trajectory checker $c$, respectively.

Specialists use tools available to their role to investigate the task and test candidate code. \textsc{Observe} and \textsc{Inspect} expose state and geometry without advancing the simulation, while \textsc{Test} checks PDDL definitions and Python implementations. Results from \textsc{Plan} and \textsc{Rollout} guide revision by exposing planning failures, execution faults, and effect mismatches, \ie discrepancies between expected and measured state changes. An optional research mode extends this investigation with documentation retrieval, API inspection, and \textsc{Experiment}, which runs diagnostic Python scripts. A local Model Context Protocol (MCP) server provides these tools to Claude Code~\cite{anthropic2025claudecode} and Codex~\cite{openai2025codex}.

The \textbf{Diagnosis Agent} helps interpret failures whose source is unclear. An effect mismatch may reflect an ineffective motion or a predicate test that misreads the measured state. Recorded motion and joint states help distinguish these causes before the Orchestrator Agent issues a sampler or predicate-test revision. The Diagnosis Agent returns hypotheses and suggested tests without modifying program code.

After a revision, earlier test results may no longer apply to the current program. The runtime harness, which executes all tests and rollouts, therefore requires new checks of all code that depends on the change. Updating a sampler, a predicate test, or the checker preserves the skeleton but requires another execution test. Updating the domain requires rebuilding the problem, predicate tests, and samplers, and recomputing the skeleton. Full-plan execution tests (Sec.~\ref{sec:m_grounding}) use only code checked against its current dependencies.

\subsection{Program Execution and Testing}
\label{sec:m_grounding}

Once the task model, predicate tests, samplers, and checker each pass \textsc{Test}, the runtime harness evaluates whether their combined execution completes the task from the development state $x_{\mathrm{dev}}$. Samplers propose parameters $\theta_i$ for successive actions $a_i$ from the preceding state $x_{i-1}$. When a candidate sequence does not complete the task, depth-first search backtracks to an earlier action and tries another candidate $\theta_i$~\cite{srivastava2014combined}, resetting the simulator and replaying the preceding actions. The code and skeleton remain fixed throughout this search.

Predicate tests guide the search by comparing measured states with expected action effects. The search explores candidates without measured mismatches first and prefers fault-free execution among both matching and mismatching candidates. Mismatches do not exclude a candidate because the tests themselves may be incorrect. Predicates that cannot be evaluated from the simulator state are recorded separately. Candidate counts are capped per action, and the total search budget, including all action executions and replays, is proportional to skeleton length.

The checker $c$ selects an executable plan $\pi$ for final replay. If $c$ accepts no candidate, the runtime selects the sequence that executed the most actions, breaking ties by fewer execution faults and then fewer effect mismatches. The selected sequence is replayed from the development state and judged by a success check $E$, outside the search budget. \textsc{ExecutePlan} returns the resulting status $s_{\mathrm{dev}}$ and feedback $F$. Benchmark experiments use the provided success check as $E$, while demonstration generation retains trajectories using $c$ (Sec.~\ref{sec:m_collection}).

Success at the development state $x_{\mathrm{dev}}$ is followed by testing on the validation states $\mathcal H$ to confirm that the program succeeds on other scene configurations. \textsc{Confirm} repeats search and replay with code and skeleton fixed, returning feedback $F$ and status $s_{\mathcal H}$ under the same check $E$. The program is frozen only after success at $x_{\mathrm{dev}}$ and every state in $\mathcal H$. Otherwise, execution feedback guides further repair.

Algorithm~\ref{alg:authoring} summarizes authoring and testing for one task. \textsc{Develop} denotes the specialist's tool-use loop with archive retrieval for an assignment $w$, returning candidate PDDL or Python code $u$ and feedback $F$.

\begin{algorithm}[t]
\caption{TAMP program authoring and testing}
\label{alg:authoring}
\small
\algtext*{EndIf}\algtext*{EndWhile}
\begin{algorithmic}[1]
\Require Instruction $\ell$, simulator $\mathcal X$, archive, success check $E$
\Require Development state $x_{\mathrm{dev}}$, validation states $\mathcal H$
\Ensure Frozen program $\mathcal C$ or \textsc{Failure}
\State Initialize $\mathcal C$, skeleton $\hat\pi$, and feedback $F$
\While{authoring budget remains}
  \State $(r,w)\gets\Call{Orchestrator}{\mathcal C,F}$ \Comment{role, assignment}
  \If{$r$ is Diagnosis}
    \State Update $F$ with diagnostic advice
    \State \textbf{continue}
  \EndIf
  \State $(u,F)\gets\Call{Develop}{r,w,\mathcal C,F,\text{archive}}$
  \If{$u$ fails \textsc{Test}} \Comment{PDDL or Python checks}
    \State \textbf{continue}
  \EndIf
  \State Store $u$ in $\mathcal C$ and invalidate dependent results
  \If{$\mathcal D,\mathcal Q$ pass \textsc{Test} and no valid skeleton is available}
    \State $\hat\pi\gets\Call{Plan}{\mathcal D,\mathcal Q}$
    \State Add planning feedback to $F$
  \EndIf
  \If{$\hat\pi$ is valid and $\Phi,\Sigma,c$ pass \textsc{Test}}
    \State $(s_{\mathrm{dev}},F)\gets\Call{ExecutePlan}{\hat\pi,\mathcal C,\mathcal X,x_{\mathrm{dev}},E}$
    \If{$s_{\mathrm{dev}}=\textsc{Success}$} \Comment{success at $x_{\mathrm{dev}}$}
      \State Mark verified code eligible for archiving
      \State $(s_{\mathcal H},F)\gets\Call{Confirm}{\hat\pi,\mathcal C,\mathcal X,\mathcal H,E}$
      \If{$s_{\mathcal H}=\textsc{Success}$} \Comment{success on all $\mathcal H$}
        \State \Return $\Call{Freeze}{\mathcal C}$
      \EndIf
    \EndIf
  \EndIf
\EndWhile
\State \Return \textsc{Failure}
\end{algorithmic}
\end{algorithm}

\subsection{Program Archive and Retrieval}
\label{sec:m_archive}

Code that succeeds at $x_{\mathrm{dev}}$ becomes eligible for archiving and reuse on subsequent tasks. The archive stores this code with its test results and dependency versions. Sampler entries also record action argument types and effect predicates, object dimensions, and gripper clearance. When a repair succeeds, its entry pairs the revised code with the previous implementation and the errors that prompted the repair.

Retrieval supplies each specialist with relevant code and the reasons for each match. Retrieval ranks sampler entries by action similarity, object dimensions, and gripper clearance, excluding code that requires unavailable scene queries. The specialist adapts this code to the current task and submits it to the same checks and execution tests as newly written code. \textsc{Search} and \textsc{Fetch} support additional retrieval during an assignment.

The archive also informs task ordering. The \textbf{Curriculum Agent} uses previous outcomes and available archived code to recommend tasks by likely solvability and opportunities to reuse and extend the archive.

\subsection{Demonstration Generation}
\label{sec:m_collection}

The frozen program $\mathcal C$ generates demonstrations across object placements that preserve the initial facts $\mathcal I$ and goal conditions $\mathcal G$. For each rollout, \textsc{Plan} obtains a skeleton $\hat\pi$ from the stored domain and problem, and samplers bind its parameters $\theta_i$ from the current simulator state. The agent-written checker $c$ selects trajectories to record as demonstrations, without a simulator-provided success check. Because the program is frozen, collection proceeds in parallel simulation environments without further coding-model calls.
\section{Experiments}
\label{sec:experiments}

Through four research questions (RQs), we evaluate \sysname{} as a demonstration generation system built around coding agents. RQ1--3 use benchmark success checks to evaluate program performance.
\begin{enumerate}[label=\textbf{RQ\arabic*:},leftmargin=2.7em,itemsep=1pt,topsep=2pt,parsep=0pt]
  \item How reliably do generated programs complete tasks under position and task perturbations?
  \item Can the framework develop programs that solve a broad range of manipulation tasks, including deformable manipulation and contact-rich assembly?
  \item Does archive reuse improve task coverage under a fixed token budget?
  \item Can policies trained on generated demonstrations perform real-world manipulation tasks?
\end{enumerate}

\subsection{RQ1: Program Reliability}
\label{sec:exp1}

\textbf{Setup.}
We evaluate generated programs on the Object, Goal, and Spatial suites of LIBERO-PRO~\cite{zhou2025liberopro}, each with 10 tasks. Position perturbations change object placements, while task perturbations change the target object or required action. These conditions test whether programs complete tasks beyond the initial states used to develop them. Program development and validation use seeds 51--100. For this experiment, we set $|\mathcal{H}|=3$ and randomly select the validation seeds from this range (Sec.~\ref{sec:m_grounding}). We then evaluate the frozen programs on seeds 1--50, which are excluded from development and validation. Each setting in Table~\ref{tab:libero_pro_results} is tested once per task, evaluation seed, and perturbation, for 3{,}000 program evaluations per setting. These evaluations test frozen programs rather than independently repeated authoring runs. Each evaluation may try multiple motion candidates and replay preceding actions.

\textbf{Comparisons.}
We compare with the published results of ASPIRE~\cite{lu2026aspire} and CaP-Agent0~\cite{fu2026capx}. ASPIRE develops a task program before evaluating it on unseen initial states. CaP-Agent0 generates and revises code separately for each evaluation episode. Both estimate object locations from RGB and depth observations, while \sysname{} directly queries object poses and geometry from the simulator.

We use Claude Code with Claude Opus~4.6 and Opus~5, whose model identifiers are \texttt{claude-opus-4-6} and \texttt{claude-opus-5}. We set the reasoning effort to \texttt{high} and enforce a 20M-token budget for program authoring. We also examine three framework variants, all using Opus~5. \emph{w/o Orchestrator} replaces the Orchestrator Agent with a fixed workflow of program-writing and repair steps. \emph{w/o Curriculum} processes tasks in suite order. \emph{w/o Research} removes tools that retrieve documentation, inspect APIs, and execute standalone geometry-inspection scripts.

\begin{table}[!t]
    \centering
    \caption{\textbf{Success rates (\%) on LIBERO-PRO under position and task perturbations.} $\dagger$ denotes results reported in the original papers for CaP-Agent0~\cite{fu2026capx} and ASPIRE~\cite{lu2026aspire}.}
    \label{tab:libero_pro_results}
    \small
    \renewcommand{\arraystretch}{1.08}
    \setlength{\tabcolsep}{1.5pt}
    \begin{tabular*}{\columnwidth}{@{\extracolsep{\fill}}lccccccc@{}}
        \toprule
        \textbf{Setting}
        & \multicolumn{2}{c}{Object}
        & \multicolumn{2}{c}{Goal}
        & \multicolumn{2}{c}{Spatial}
        & \textbf{Avg.} \\
        \cmidrule(lr){2-3}
        \cmidrule(lr){4-5}
        \cmidrule(lr){6-7}
        & Pos & Task
        & Pos & Task
        & Pos & Task & \\
        \midrule
        CaP-Agent0$^\dagger$ & 22 & 18 & 26 & 17 & 12 & 14 & 18.2 \\
        ASPIRE$^\dagger$ & 98 & 95 & 81 & 45 & 51 & 60 & 71.7 \\
        \midrule
        \multicolumn{8}{@{}l}{\sysname{}} \\
        \quad Opus 5
        & \textbf{100} & \textbf{100} & \textbf{87}
        & 79 & \textbf{95} & \textbf{95} & \textbf{92.7} \\
        \quad Opus 4.6 & 90 & 98 & 73 & 75 & 66 & 73 & 79.2 \\
        \midrule
        \multicolumn{8}{@{}l}{\textit{Ablations (Opus 5)}} \\
        \quad w/o Research
        & 97 & \textbf{100} & 77 & \textbf{86} & 88 & 93 & 90.2 \\
        \quad w/o Curriculum
        & \textbf{100} & \textbf{100} & 80 & 70 & 94 & 86 & 88.3 \\
        \quad w/o Orchestrator
        & \textbf{100} & 98 & 78 & 56 & 74 & 88 & 82.3 \\
        \bottomrule
    \end{tabular*}
\end{table}

\begin{figure}[!t]
  \centering
  \includegraphics[width=\columnwidth]{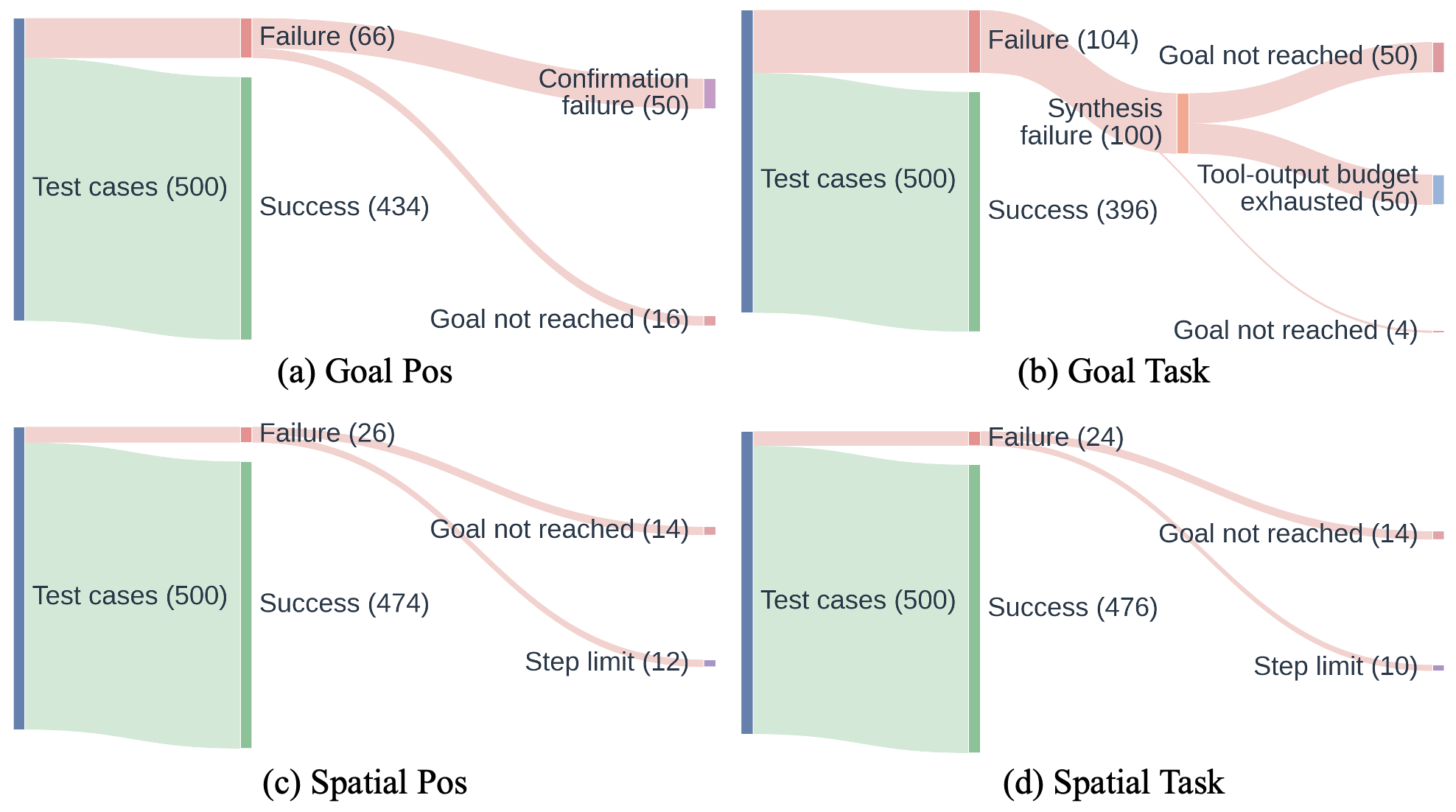}
  \caption{\textbf{Failure analysis of Opus~5 on LIBERO-PRO.} Each diagram traces the 500 test cases of a setting on the Goal and Spatial suites to success or to the cause of failure under position (Pos) and task (Task) perturbations. The Object suite is omitted because all of its evaluations succeeded.}
  \label{fig:failure}
\end{figure}

\textbf{Results and Discussion.}
With Opus~5, \sysname{} achieves 92.7\% mean program success on held-out LIBERO-PRO states (Table~\ref{tab:libero_pro_results}). This high success rate across position and task perturbations supports using the generated programs as reliable sources of demonstrations. Repeated execution requires no further coding-model calls.

Fig.~\ref{fig:failure} traces the Opus~5 failures on the Goal and Spatial suites, the two suites with failures, to their causes. The suites fail for different reasons. On Goal, most failures arise during program authoring. Under task perturbations, 100 of the 104 failures are synthesis failures from two tasks whose programs were never frozen within the authoring budget, one because authoring exhausted the tool-output budget and one because no candidate program reached the goal during authoring. Under position perturbations, 50 of the 66 failures come from one task whose program failed \textsc{Confirm} on the validation states. The remaining 4 and 16 failures occur when executing frozen programs. On Spatial, every program was frozen, and all 26 and 24 failures occur during execution, with 14 rollouts per setting not reaching the goal and 12 and 10 rollouts exceeding the step limit of the episode. Program authoring therefore bounds success on Goal, whereas execution bounds success on Spatial, where the step limit accounts for roughly half of the failures.

With Opus~4.6, the coding model used by ASPIRE, \sysname{} achieves 79.2\% mean success compared with 71.7\% for ASPIRE. The advantage therefore also holds with a shared coding model. \sysname{} combines agentic program development with direct access to simulator poses and geometry, allowing agents to construct and test TAMP programs on privileged simulator state. This result supports exploiting privileged simulator information for demonstration generation.

Among the ablations, \emph{w/o Orchestrator} shows the largest gap from the full framework with Opus~5, reaching 82.3\% mean success. This gap is consistent with a benefit of selecting development and repair steps from execution feedback. \emph{w/o Curriculum} and \emph{w/o Research} reach 88.3\% and 90.2\%, respectively. Their smaller gaps suggest benefits from adapting task order to prior progress and from additional investigation of simulator APIs and scene geometry.

\subsection{RQ2: Manipulation Task Diversity}
\label{sec:exp2}

\textbf{Setup.}
We evaluate task success in deformable manipulation with Franka Rope and Humanoid Teddy from SoftMimicGen~\cite{moghani2026softmimicgen}, and in contact-rich assembly with Peg Insert and Gear Mesh from Factory~\cite{narang2022factory}. The instruction for Franka Rope is \textit{``Bring the two ends of the rope on the table together, then open the gripper and lift it clear of the rope.''} For Humanoid Teddy, it is \textit{``Put the teddy bear inside the yellow container.''} For Peg Insert, it is \textit{``Insert the peg the gripper is holding into the hole.''} For Gear Mesh, it is \textit{``Place the medium gear the gripper is holding onto its shaft on the gear base.''} Evaluation uses seeds 1--30. For \sysname{}, program development uses seeds 31--50 with $|\mathcal H|=2$ validation states (Sec.~\ref{sec:m_grounding}).

\textbf{Comparisons.}
We run CaP-Agent0, RATs~\cite{zhang2026playful}, and \sysname{} in Codex with GPT-5.6 sol and reasoning effort set to \texttt{high}. All three methods use the same task definitions, robot control commands, retry limits, and benchmark success checks, with a fixed 10M-token budget. \sysname{} reads geometry directly from the simulator and executes a frozen program, while CaP-Agent0 generates code during task execution. RATs uses the same development seeds as \sysname{}, restricts program search to these seeds, and freezes the resulting task program before final evaluation. If RATs cannot solve a task during development, we report $0^\ddagger/30$ without running the final evaluation.

\textbf{Results and Discussion.}
\sysname{} solves all four tasks, exceeding 90\% success on both assembly tasks (Table~\ref{tab:hardregimes}). RATs achieves 43.3\% on Peg Insert but fails to solve the other three tasks during program development, and CaP-Agent0 does not exceed 33.3\% on any task. On Humanoid Teddy, RATs exhausts its budget on sideways grasp attempts despite the required downward-facing hand orientation.

\sysname{} reaches 40\% success on Humanoid Teddy. Frequent drops after pickup suggest that grasp candidates must be tested through the subsequent motion to validate both pickup and object retention.

In Gear Mesh, the generated program appears to compute the insertion rotation from gear-meshing geometry. This shows how agents use detailed geometry to translate a contact constraint into a motion parameter, then test and revise it with simulator feedback. The resulting reusable programs can then generate demonstrations for these tasks.

\begin{table}[!t]
    \centering
    \caption{\textbf{Task success on deformable and contact-rich manipulation.} $\ddagger$ denotes tasks RATs could not solve during development, reported as zero without final evaluation.}
    \label{tab:hardregimes}
    \small
    \renewcommand{\arraystretch}{1.08}
    \begin{tabular*}{\columnwidth}{@{\extracolsep{\fill}}lcccc@{}}
        \toprule
        & \multicolumn{2}{c}{SoftMimicGen}
        & \multicolumn{2}{c}{Factory} \\
        \cmidrule(lr){2-3}\cmidrule(l){4-5}
        Method & \shortstack{Franka\\Rope} & \shortstack{Humanoid\\Teddy}
        & \shortstack{Peg\\Insert} & \shortstack{Gear\\Mesh} \\
        \midrule
        CaP-Agent0 & 0/30 & 0/30 & 10/30 & 1/30 \\
        RATs & $0^\ddagger/30$ & $0^\ddagger/30$ & 13/30 & $0^\ddagger/30$ \\
        \sysname{} & \textbf{26/30} & \textbf{12/30}
        & \textbf{29/30} & \textbf{28/30} \\
        \bottomrule
    \end{tabular*}
\end{table}

\subsection{RQ3: Program Authoring Efficiency}
\label{sec:exp3}

\textbf{Setup.}
We compare task coverage with and without archive reuse under a 20M-token budget for program authoring. The archive starts with code from programs authored by Opus~5 on the Object, Goal, and Spatial suites, without using LIBERO-10 instructions. It is then expanded during authoring on the 10 tasks of the LIBERO-10 suite in LIBERO-PRO, so that later tasks can retrieve code written for earlier ones. Program development uses seeds 11--15 with $|\mathcal H|=2$ validation states (Sec.~\ref{sec:m_grounding}). Each frozen program is then evaluated on ten initial states from seeds 1--10. We plot the number of successful tasks against cumulative LLM calls, \ie calls to the coding model during authoring, separately for position and task perturbations.

\textbf{Comparisons.}
Both conditions use Opus~5. Without reuse, agents develop each task's program independently and retrieve no archived code. With reuse, agents retrieve and adapt code from the source suites and previously added LIBERO-10 programs (Sec.~\ref{sec:m_archive}). The simulator, robot controller, benchmark success checks, development seeds, and token budget are the same in both conditions.

\begin{figure}[!t]
  \centering
  \includegraphics[width=\columnwidth]{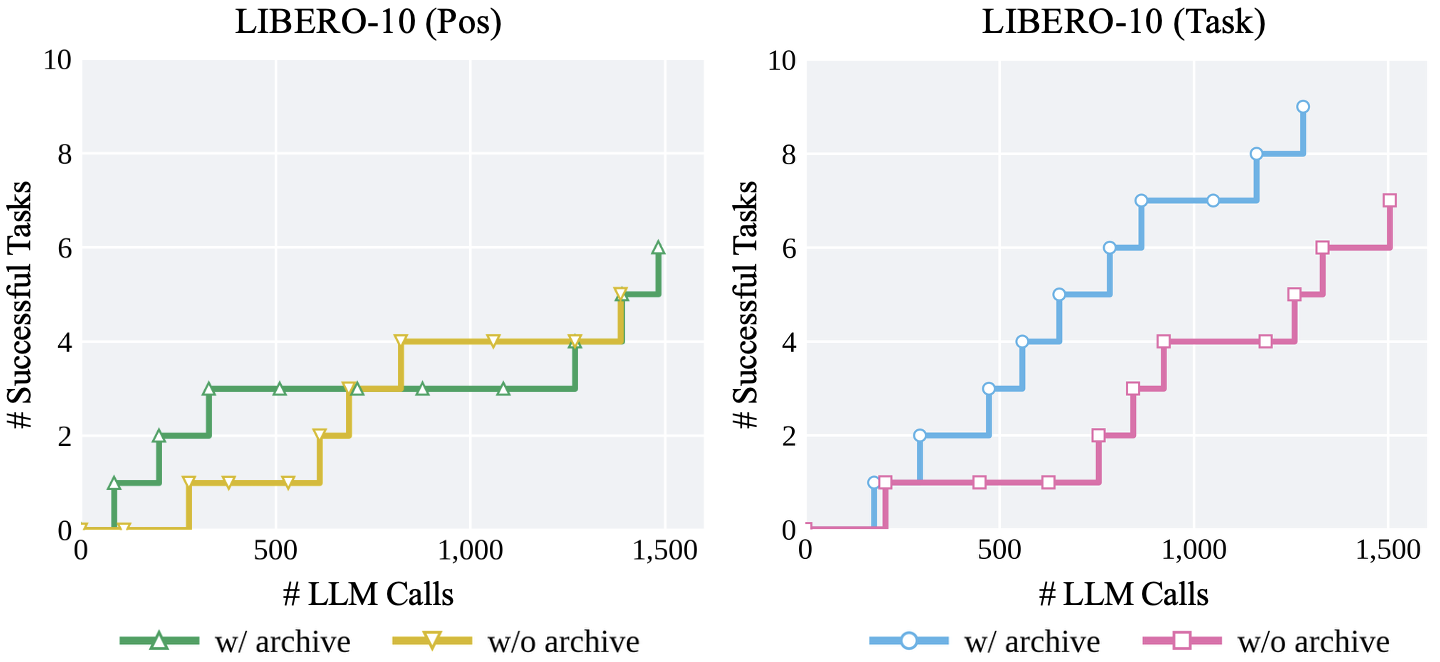}
  \caption{\textbf{Archive reuse on LIBERO-10 in LIBERO-PRO.} Number of successful tasks as a function of LLM calls, with and without archive reuse, under position perturbations (left) and task perturbations (right). Program authoring uses a 20M-token budget.}
  \label{fig:archive}
\end{figure}

\textbf{Results and Discussion.}
Archive reuse increases final task coverage in both perturbation settings under the token budget (Fig.~\ref{fig:archive}). With reuse, 6 tasks succeed under position perturbations and 9 under task perturbations, compared with 5 and 7 without reuse. Each additional solved task provides another program for generating demonstrations, extending the range of data the framework can produce. The position-perturbation curves cross during development, so the final improvement does not imply an advantage at every intermediate call count. The experiment combines transfer from the source suites with reuse among LIBERO-10 tasks, and the curves do not identify which retrieved code or repair steps explain the difference.

\subsection{RQ4: Policy Learning from Generated Data}
\label{sec:exp4}

\begin{figure}[!t]
    \centering
    \includegraphics[width=\columnwidth]{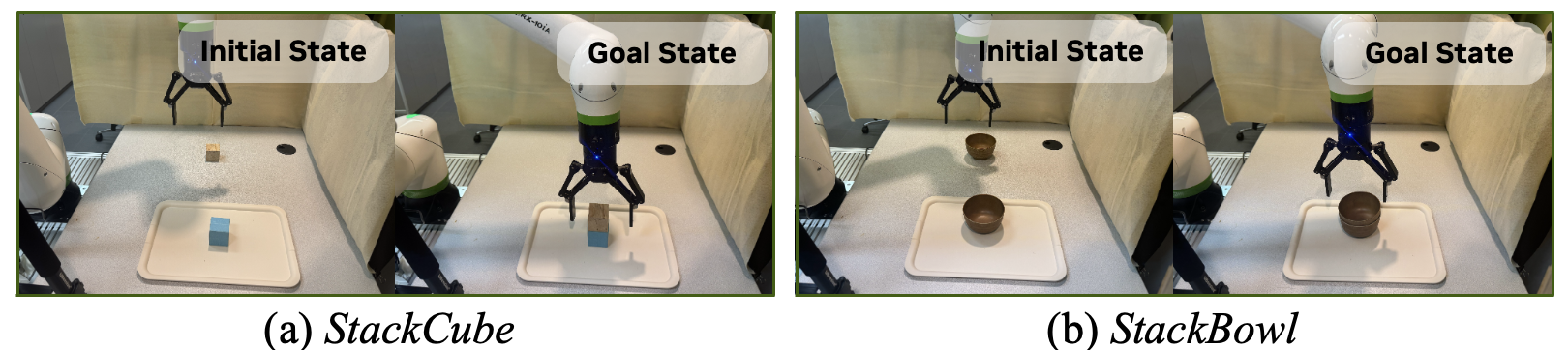}
    \caption{\textbf{Real-world manipulation tasks.} Initial state (left) and goal state (right) for each task. The instruction for (a) \textit{StackCube} is \textit{``Stack the wood block cube on the blue block cube.''} For (b) \textit{StackBowl}, it is \textit{``Pick up the bowl on the table and stack it on top of the bowl on the tray.''}}
    \label{fig:real_tasks}
\end{figure}

\begin{figure}[!t]
    \centering
    \includegraphics[width=\columnwidth]{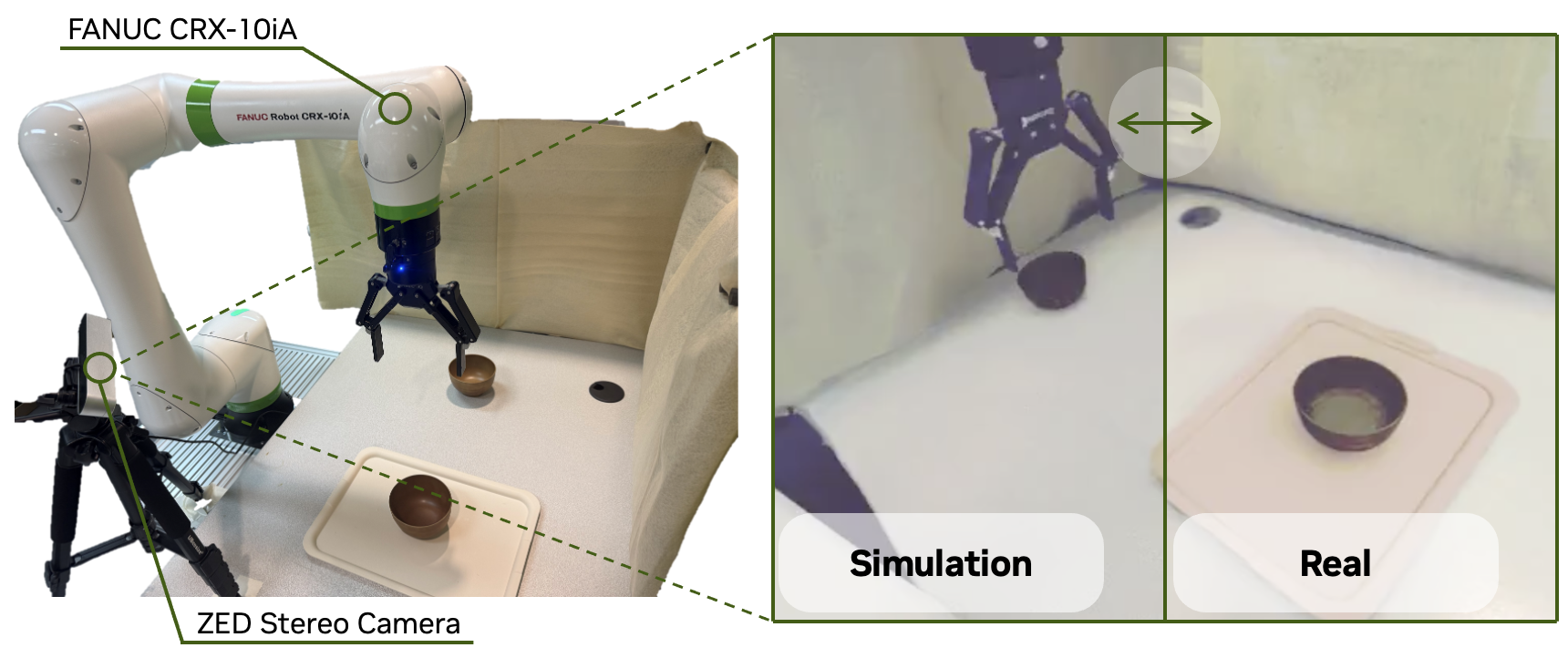}
    \caption{\textbf{Real-world environment and Real2Sim reconstruction.} The robot workspace (left) and camera views from the reconstructed simulation and the real world (right).}
    \label{fig:exp4}
\end{figure}

\textbf{Setup.}
We evaluate whether demonstrations produced by \sysname{} can train policies that perform two real-world manipulation tasks (Fig.~\ref{fig:real_tasks}). Both tasks use a FANUC CRX-10iA robot and a ZED stereo camera. We reconstruct the workspace mesh with Scaniverse~\cite{nianticScaniverse} and object meshes with TRELLIS.2~\cite{xiang2025trellis2}. With ChArUco boards, we align the workspace and calibrate the external camera. We place these meshes and the robot model in Isaac Lab~\cite{mittal2025isaaclab} for program authoring and demonstration collection (Fig.~\ref{fig:exp4}).

For each task, \sysname{} uses the instruction, privileged simulator state, and execution feedback to develop a TAMP program (Sec.~\ref{sec:m_agents}). Each validated program is frozen and executed in 64 parallel simulation environments (Sec.~\ref{sec:m_collection}) on a single NVIDIA RTX PRO 6000 Blackwell GPU (96\,GB). We collect 1{,}000 demonstrations per task, selected by the agent-written trajectory checker without simulator-provided success checks. We train SmolVLA~\cite{shukor2025smolvla} on the collected demonstrations and evaluate task success over 20 real-world trials per task, judged by a human.

\textbf{Results and Discussion.}
Program authoring takes 46\,min for \textit{StackCube} and 50\,min for \textit{StackBowl} (Table~\ref{tab:real}). Authoring and parallel collection together take 96\,min end to end for \textit{StackCube} and 124\,min for \textit{StackBowl}, yielding 164\,min and 152\,min of recorded trajectories, respectively. Dividing the recorded trajectory duration by the sum of authoring and collection time gives end-to-end generation rates of $1.71\times$ and $1.23\times$ real time. The longer \textit{StackBowl} collection time includes rejected rollouts. These rates and the repeated parallel execution of frozen programs support \sysname{} as a fast, scalable demonstration generation system.

Policies trained on these demonstrations achieve 75\% success on \textit{StackCube} and 95\% on \textit{StackBowl}. \textit{StackCube} requires more precise grasp orientation than \textit{StackBowl}. In some failed trials, the robot occluded the cube from the camera, which limited the pose cues needed to align the grasp. These results show that combining \sysname{} with Real2Sim can produce effective training data for real-world robot policies.

\begin{table}[!t]
    \caption{\textbf{Demonstration generation and real-world policy evaluation.}
    Times report program authoring, parallel collection of 1{,}000 retained
    demonstrations, and their sum. Success is assessed over 20 real-world trials.}
    \label{tab:real}
    \centering
    \footnotesize
    \setlength{\tabcolsep}{5.5pt}
    \renewcommand{\arraystretch}{1.18}
    \begin{tabular}{@{}lcccc@{}}
        \toprule
        Task &
        \shortstack{Authoring\\(min)} &
        \shortstack{Collection\\(min)} &
        \shortstack{Total\\(min)} &
        Success \\
        \midrule
        \textit{StackCube} & 46 & 50 & 96  & 15/20 \\
        \textit{StackBowl} & 50 & 74 & 124 & 19/20 \\
        \bottomrule
    \end{tabular}
\end{table}
\section{Conclusion}
\label{sec:conclusion}

We presented \sysname{}, an agentic framework that constructs reusable TAMP experts in simulation. Coding agents combine scene inspection, planning, and code execution to develop these experts without source demonstrations. Archived code supports program authoring for subsequent tasks. Frozen programs run in parallel without further coding-model calls, and agent-written trajectory checkers select the demonstrations to record. Experiments show program reliability under perturbations, success on rigid and deformable manipulation and assembly, coverage gains from archive reuse, and real-world policy execution after training on generated data.

The framework relies on privileged state measurements and a simulation environment matching the target scene. Real-world evaluation is limited to two tasks. We will integrate Real2Sim pipelines that reconstruct articulated and deformable objects to broaden task coverage and assess data utility for policy learning. We will also extend data generation beyond episodic pick-and-place to lifelong mobile manipulation in households.

\addtolength{\textheight}{-0cm} 

\bibliographystyle{IEEEtran}
\bibliography{ref}

\end{document}